\documentclass[10pt,twocolumn,letterpaper]{article}
\PassOptionsToPackage{table}{xcolor}
\usepackage{cvpr}    
\usepackage{cuted}

\definecolor{cvprblue}{rgb}{0.21,0.49,0.74}
\usepackage[pagebackref,breaklinks,colorlinks,allcolors=cvprblue]{hyperref}
\usepackage{comment}

\title{Rectifying Class-Agnostic Supervision\\for Open-Vocabulary 3D Occupancy Prediction}

\author{
Minwoo Kim \quad
Sanghyeok Choi \quad
Woosang Jeon \quad
Taehyun Jung \quad
Taehyeong Kim$^{\dagger}$\\
Seoul National University\\
{\tt\small \{minwoo.kim, cholsang83, jwoosang1, jth135, taehyeong.kim\}@snu.ac.kr}
}

\begin{document}
\maketitle

\begingroup
\renewcommand{\thefootnote}{\fnsymbol{footnote}}
\footnotetext[2]{Corresponding author.}
\endgroup

\begin{strip}
\centering
\includegraphics[width=\textwidth]{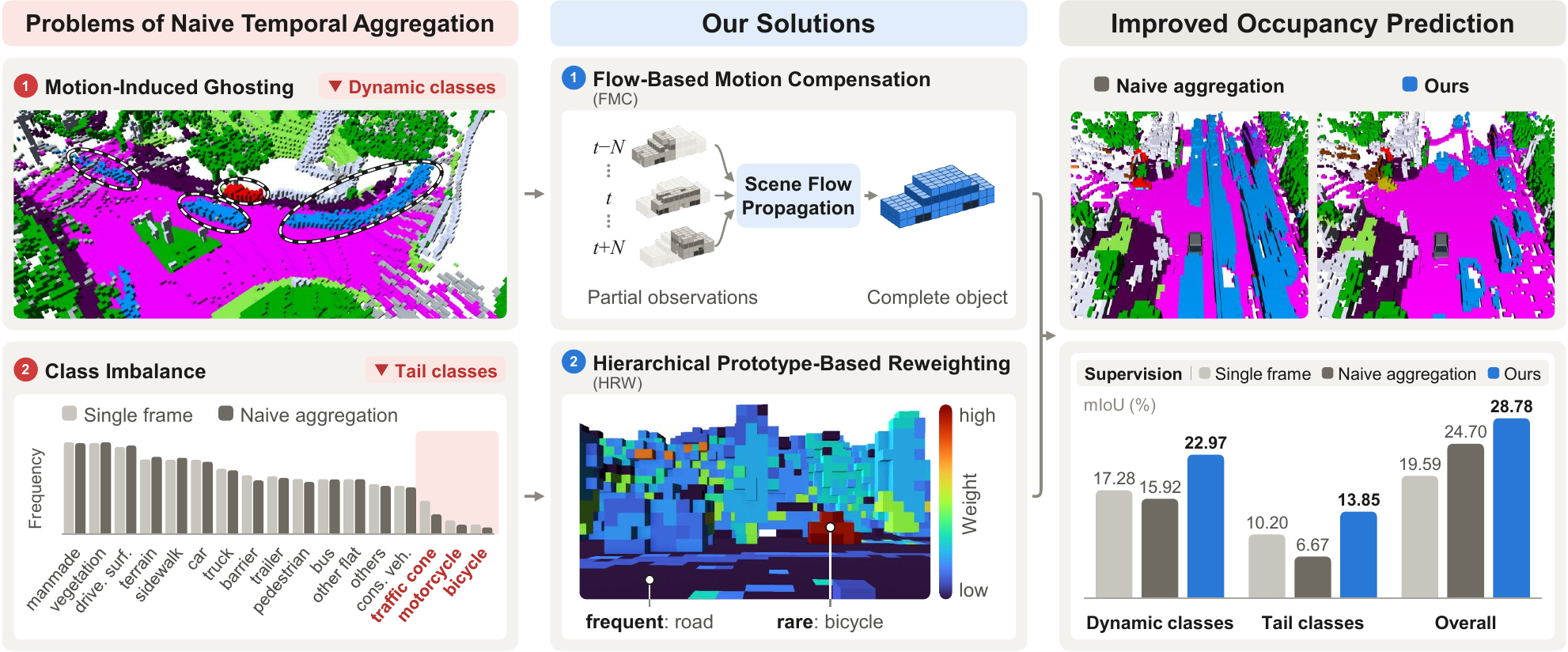}
\captionsetup{hypcap=false}
\captionof{figure}{\textbf{Rectifying class-agnostic supervision.}
Naive temporal aggregation of LiDAR sweeps introduces motion-induced ghosting and class imbalance into the supervision, which degrade prediction performance on dynamic classes and tail classes (left).
Flow-based motion compensation (FMC) and hierarchical prototype-based reweighting (HRW) address both without assigning semantic classes (middle).
A network trained on the rectified supervision improves dynamic, tail, and overall mIoU over one trained with naive aggregation (right).
}

\captionsetup{hypcap=true}
\label{fig:teaser}
\end{strip}

\begin{abstract}
Self-supervised open-vocabulary 3D occupancy prediction aims to learn scene geometry and semantics without manual 3D annotations or a fixed set of classes.
Class-agnostic supervision pursues this goal by distilling foundation-model features into 3D without assigning semantic classes, and its targets become dense when LiDAR sweeps are aggregated over time.
Without annotated 3D boxes or semantic masks to align moving objects, however, naive aggregation leaves ghosting around them and underrepresents rare feature patterns.
We rectify this supervision offline with two methods, requiring no manual 3D annotations or semantic class assignments.
To suppress ghosting, flow-based motion compensation (FMC) carries moving points across consecutive sweeps with a pretrained scene-flow model.
Hierarchical prototype-based reweighting (HRW) then addresses the imbalance by up-weighting rare feature patterns identified by coarse and fine prototypes.
On Occ3D-nuScenes, the rectified supervision improves both camera-only and camera--LiDAR networks.
With a lightweight camera--LiDAR network, it reaches 28.78\% mIoU at 11.24 FPS on an RTX 4090, 4.44 points higher and about 20$\times$ faster than the strongest compared class-agnostic method.

\end{abstract}
\section{Introduction}
\label{sec:introduction}

3D semantic occupancy prediction estimates the geometry and semantics of a scene at the voxel level, providing a dense spatial representation for autonomous driving~\cite{cao2022monoscene,huang2023tri,tian2023occ3d,wei2023surroundocc,tong2023scene,wang2023openoccupancy}.
Supervised methods, however, rely on dense 3D annotations, which are costly to obtain and limit the predictions to a fixed set of classes.
Self-supervised open-vocabulary approaches~\cite{vobecky2023pop,li2025ago,boeder2025langocc,jiang2025gausstr} aim to remove both limitations, learning without manual 3D annotations and recognizing classes specified by text queries at inference.
Class-agnostic supervision~\cite{vobecky2023pop,boeder2025langocc,jiang2025gausstr,zhao2026shelfgaussian} goes one step further, assigning no semantic class to the training targets and instead distilling continuous features of foundation models~\cite{radford2021learning,oquab2023dinov2}.

Constructing such supervision accurately remains difficult.
Rendering-based approaches~\cite{pan2024renderocc,huang2024selfocc,zhang2023occnerf,gan2025gaussianocc,boeder2025gaussianflowocc,boeder2025langocc,jiang2025gausstr} supervise 3D through 2D images, which can leave depth ambiguities~\cite{boeder2026shelfocc}.
Direct 3D supervision from LiDAR avoids this ambiguity, but a single sweep yields sparse targets~\cite{vobecky2023pop}.
Recent approaches obtain denser 3D targets by aggregating observations over time, yet they typically align moving objects with annotated 3D boxes~\cite{zheng2024veon,yu2025language,zhao2026shelfgaussian} or semantic masks~\cite{boeder2026shelfocc}.
Dense 3D supervision therefore often relies on manual 3D annotations or semantic class assignments.

Without such dependence, LiDAR sweeps are aggregated into dense targets by ego-motion alignment alone, which we refer to as naive temporal aggregation.
It introduces two problems in class-agnostic supervision, as shown in \cref{fig:teaser}.
First, moving objects remain at different positions across sweeps, which causes ghosting in the geometry targets and misplaces the feature targets attached to the same points.
Second, aggregation itself can worsen feature imbalance, as additional sweeps mostly fill large surfaces such as roads, leaving rare feature patterns a smaller share of a uniform distillation loss.
Consequently, temporal aggregation can raise the overall mIoU over a single sweep while lowering that of the three rarest classes (\cref{fig:teaser}).

In this study, we address both problems without manual 3D annotations or semantic class assignments.
We propose flow-based motion compensation (FMC), which aligns moving points across sweeps using a pretrained scene-flow model~\cite{zhang2026synflow} to suppress ghosting.
Since scene flow is defined only between consecutive LiDAR sweeps, FMC moves each point toward the current sweep one sweep at a time, so that points from distant sweeps can also be accumulated.
We further propose hierarchical prototype-based feature reweighting (HRW), which mitigates feature imbalance by weighting each feature target according to how rare its pattern is among coarse and fine feature prototypes.
Unlike class-wise reweighting~\cite{cui2019class,zheng2024veon}, HRW requires no semantic class assignments.

Both methods operate only during offline supervision construction and thus add no inference cost.
The resulting supervision can also be applied to various existing occupancy networks with minor modifications.
We validate it on four camera-only~\cite{huang2021bevdet,huang2023tri} and camera--LiDAR networks~\cite{chen2025alocc,yang2025daocc} on Occ3D-nuScenes~\cite{tian2023occ3d}.
On every network, it improves over naive aggregation, with the largest gains on dynamic and tail classes.
With DAOcc~\cite{yang2025daocc}, it reaches 28.78\% mIoU at 11.24 FPS on an RTX 4090, which is 4.44 points higher and about 20$\times$ faster than ShelfGaussian~\cite{zhao2026shelfgaussian}, the strongest compared class-agnostic method.

Our contributions are as follows:
\begin{itemize}
    \item We propose flow-based motion compensation, which carries moving LiDAR points to the current sweep by propagating scene flow sweep by sweep and interpolating it at unobserved positions.
    \item We propose hierarchical prototype-based reweighting, which estimates feature rarity from coarse and fine prototypes and controls the reweighting strength separately at each level.
    \item Our supervision yields the highest mIoU among the compared methods without 3D annotations while keeping inference fast, and module analyses show that FMC and HRW complement each other.
\end{itemize}

\begin{figure*}[ht]
\centering
\includegraphics[width=\textwidth]{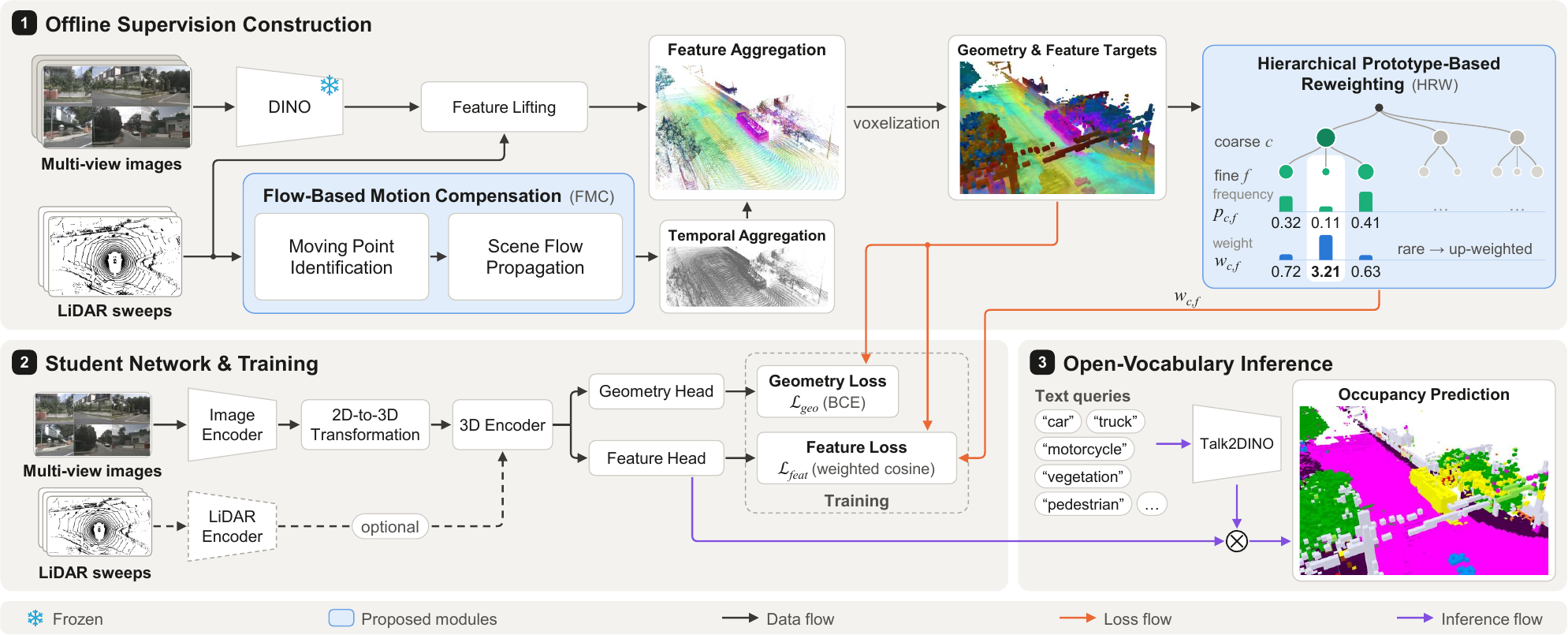}
\caption{\textbf{Framework overview.}
(1) Offline, flow-based motion compensation (FMC) aligns multi-sweep LiDAR points and their image features into geometry and feature targets, and hierarchical prototype-based reweighting (HRW) weights each feature target by the rarity of its pattern.
(2) The network learns from these weighted targets, and (3) text queries assign classes to its predicted voxels at inference.}
\label{fig:framework_overview}
\end{figure*}

\section{Related Work}
\label{sec:related_work}
\subsection{Self-Supervised 3D Occupancy Prediction}
Supervised occupancy networks are trained with manually annotated 3D labels~\cite{cao2022monoscene,li2023voxformer,huang2023tri,zhang2023occformer,ma2024cotr,wang2024panoocc}, which benchmarks densify by aggregating annotated LiDAR sequences~\cite{tian2023occ3d,wei2023surroundocc,tong2023scene,wang2023openoccupancy}.
To reduce this annotation cost, rendering-based approaches project 3D predictions into images and supervise them with 2D depth, appearance, or semantic cues~\cite{pan2024renderocc,huang2024selfocc,zhang2023occnerf,wang2024distillnerf,gan2025gaussianocc,boeder2025gaussianflowocc,jiang2025gausstr}.
Supervising 3D through 2D, however, can leave depth ambiguities along camera rays~\cite{boeder2026shelfocc}.
Direct 3D supervision therefore returns to explicit 3D targets, constructed from LiDAR points or foundation-model geometry rather than from manual semantic labels~\cite{vobecky2023pop,zheng2024veon,yu2025language,boeder2026shelfocc,zhao2026shelfgaussian,lilja2025queryocc}.
Our work belongs to this line and, like LOcc~\cite{yu2025language} and ShelfOcc~\cite{boeder2026shelfocc}, improves the supervision rather than the network.

These targets become dense only through temporal aggregation, where ego-motion alone leaves moving objects as ghosting trails.
Benchmarks remove them with annotated box tracks~\cite{tian2023occ3d,wei2023surroundocc}, and label-efficient pipelines keep this \emph{object-level} strategy with 3D boxes~\cite{zheng2024veon,yu2025language,zhao2026shelfgaussian} or semantic masks~\cite{boeder2026shelfocc}.
Extending these pipelines to new driving environments may require collecting additional box annotations or adapting the classes used for motion handling.
\emph{Point-level} motion estimation, such as LiDAR scene flow~\cite{li2021neural,vedder2024zeroflow,lin2024icp,zhang2024deflow,zhang2026deltaflow,zhang2026teflow,zhang2026synflow} and point cloud accumulation~\cite{huang2022dynamic}, offers a class-agnostic alternative, but scene flow relates only adjacent sweeps and is defined only at observed points.
Our flow-based motion compensation builds on it and propagates each moving point with its image feature across tens of sweeps, which removes the need for boxes and masks and facilitates constructing temporally consistent geometry and feature targets from newly collected driving sequences.

\subsection{Open-Vocabulary 3D Occupancy Prediction}
Open-vocabulary occupancy prediction builds on the distillation of 2D image models into 3D representations~\cite{sautier2022image,peng2023openscene} and uses foundation models such as CLIP~\cite{radford2021learning} and DINOv2~\cite{oquab2023dinov2} so that voxels can be queried with text~\cite{tan2023ovo,vobecky2023pop}.
\emph{Class-dependent} approaches first assign a semantic class or text label to pixels, points, or voxels using vision-language models and supervise the network with these assignments~\cite{zheng2024veon,yu2025language,li2025ago}, or apply them at test time without training~\cite{zhang2025test}.
\emph{Class-agnostic} approaches instead distill continuous features, through LiDAR-to-image correspondences~\cite{vobecky2023pop}, differentiable rendering~\cite{boeder2025langocc,jiang2025gausstr,yan2025progressive}, or both~\cite{zhao2026shelfgaussian}, and compare them with text embeddings only at inference~\cite{barsellotti2025talking}.
Explicit class assignments generally yield higher accuracy with camera-only input, whereas class-agnostic features keep the supervision independent of any vocabulary.
Our work is class-agnostic and complementary to these methods, as it improves how the feature targets are constructed over time and weighted in the loss.

The weighting matters because aggregated targets are imbalanced.
Long-tailed recognition handles imbalance with class frequencies~\cite{cui2019class,menon2021long,kang2020decoupling}, as does class-wise reweighting in occupancy prediction~\cite{zheng2024veon}, but class-agnostic supervision has no classes to count.
Label-free alternatives estimate rarity from teacher feature similarities~\cite{yu2024knowledge} or frequency-aware prototypes~\cite{fassl}.
Our method applies such feature occurrence estimation to temporally aggregated voxel targets.
We construct coarse and fine prototypes in the frozen teacher feature space and count their occurrences across the training set.
This hierarchy captures occurrence statistics at two levels of feature granularity, which are used to reweight voxel-wise distillation and emphasize underrepresented feature patterns.
The proposed reweighting addresses the uneven composition of aggregated supervision without semantic class assignments.

\section{Method}
\label{sec:method}
\subsection{Overview}
\label{sec:overview}

Following common practice in class-agnostic occupancy learning~\cite{vobecky2023pop,zhao2026shelfgaussian}, our approach has three stages, namely offline supervision construction, student training, and open-vocabulary inference, as illustrated in \cref{fig:framework_overview}.
The supervision consists of geometry targets, feature targets, and a weight for each feature target.
We contribute two modules to its construction, flow-based motion compensation (FMC), which keeps the targets temporally consistent, and hierarchical prototype-based reweighting (HRW), which sets the weights.
Both are independent of the student architecture and add no inference overhead.

\paragraph{Offline supervision construction.}
For each training sample at time $t$, the targets are defined on an $X\times Y\times Z$ voxel grid in the ego frame of the LiDAR sweep at time $t$, which we call the reference sweep.
We align $S_{\mathrm{tgt}}$ LiDAR sweeps from past and future time steps to the reference sweep using ego-motion, and FMC further compensates for object motion, as detailed in \cref{sec:mc}.
For the geometry targets, voxels that contain aggregated points are occupied, voxels traversed only by LiDAR rays are free, and unobserved voxels are excluded from supervision.
For the feature targets, a frozen DINOv2~\cite{oquab2023dinov2} teacher extracts dense features from the multi-view images of each sweep, which are reduced by PCA to $D$ dimensions.
Each LiDAR point takes the teacher feature at its image projection, and the point features are aggregated into a feature target $\mathbf{t}_v\in\mathbb{R}^{D}$ for each voxel.
Finally, HRW assigns each feature target a weight $w_v$ in the feature loss, which grows as its feature pattern becomes rarer in the training set, as detailed in \cref{sec:rw}.

\paragraph{Student network and training.}
Given multi-view images at time $t$, optionally with the $S_{\mathrm{in}}$ most recent LiDAR sweeps, the student network predicts an occupancy logit and an $\ell_2$-normalized feature embedding $\mathbf{z}_v\in\mathbb{R}^{D}$ for each voxel.
Our supervision is independent of the architecture, so we take existing occupancy networks and replace their prediction heads with a geometry head and a feature head.
The geometry loss $\mathcal{L}_{\mathrm{geo}}$ is a binary cross-entropy on the geometry targets, balanced between occupied and free voxels.
The feature loss $\mathcal{L}_{\mathrm{feat}}$ is the weighted cosine distance between each embedding and its feature target,
\begin{equation}
\mathcal{L}_{\mathrm{feat}}
=
\frac{\sum_{v\in\mathcal{V}_{\mathrm{feat}}} w_v\left(1-\cos(\mathbf{z}_v,\mathbf{t}_v)\right)}
     {\sum_{v\in\mathcal{V}_{\mathrm{feat}}} w_v},
\label{eq:base_loss}
\end{equation}
where $\mathcal{V}_{\mathrm{feat}}$ is the set of occupied voxels that have a feature target and are visible in the images at time $t$, and $w_v$ is the HRW weight of the feature target, with $w_v=1$ giving uniform distillation.
The training objective is
\begin{equation}
\mathcal{L}=\mathcal{L}_{\mathrm{geo}}+\beta\,\mathcal{L}_{\mathrm{feat}},
\label{eq:loss}
\end{equation}
where $\beta$ balances the two losses.

\paragraph{Open-vocabulary inference.}
At inference, the classes to be predicted are defined by text queries, none of which is used during training.
Since DINOv2 features are not aligned with language, Talk2DINO~\cite{barsellotti2025talking} maps the text queries into the DINOv2 feature space, followed by the same PCA projection and $\ell_2$ normalization as the teacher features.
Each voxel is classified as occupied or free from its predicted probability, and each occupied voxel is assigned the class whose queries have the highest cosine similarity with its embedding.
The queries can be changed without retraining the student network.
For a fixed set of queries, the text embeddings are precomputed, so neither DINOv2 nor Talk2DINO needs to run at inference time.

\subsection{Flow-Based Motion Compensation}
\label{sec:mc}
As described in \cref{sec:overview}, multi-sweep LiDAR aggregation increases the coverage of the targets, but ego-motion alignment alone cannot account for moving objects, which occupy different positions across sweeps.
The resulting motion trails, often called ghosting artifacts, corrupt both the geometry targets and the feature targets attached to the same points.
Prior methods handle moving objects with semantic masks or annotated 3D bounding boxes~\cite{boeder2026shelfocc, zheng2024veon,yu2025language,zhao2026shelfgaussian}, which reintroduce semantic classes or manual 3D annotations.
We handle them without either by transporting each moving point to its position in the reference sweep with a pretrained scene-flow model.

\paragraph{Moving point identification.}
We identify moving points with scene flow, the 3D displacement of each point between consecutive observations.
For each of the $S_{\mathrm{tgt}}$ sweeps, we first separate ground points with a ground segmentation method (\eg,~\cite{paigwar2020gndnet, lee2022patchwork++, oh2022travel, lentsch2026terraseg}).
For each pair of adjacent sweeps $s$ and $s{+}1$, the non-ground points of both sweeps are transformed into the ego frame of sweep $s{+}1$, yielding ego-aligned positions $\widetilde{\mathbf{x}}_i$.
A frozen scene-flow model (\eg,~\cite{zhang2024deflow, zhang2026deltaflow, zhang2026teflow, zhang2026synflow}) then predicts flows in both directions.
Each point $i$ of sweep $s$ receives a forward flow $\mathbf{f}_i\in\mathbb{R}^3$ such that $\widetilde{\mathbf{x}}_i+\mathbf{f}_i$ is its position at sweep $s{+}1$, and each point $j$ of sweep $s{+}1$ receives a backward flow $\mathbf{b}_j\in\mathbb{R}^3$ such that $\widetilde{\mathbf{x}}_j+\mathbf{b}_j$ is its position at sweep $s$.
Because ego-motion is already compensated, these residual flows are ideally near zero for static points and primarily reflect object motion.
A point is marked as moving if its forward or backward flow has magnitude at least $\tau$, a motion threshold.

\begin{figure}[t]
    \centering
    \includegraphics[width=\linewidth]{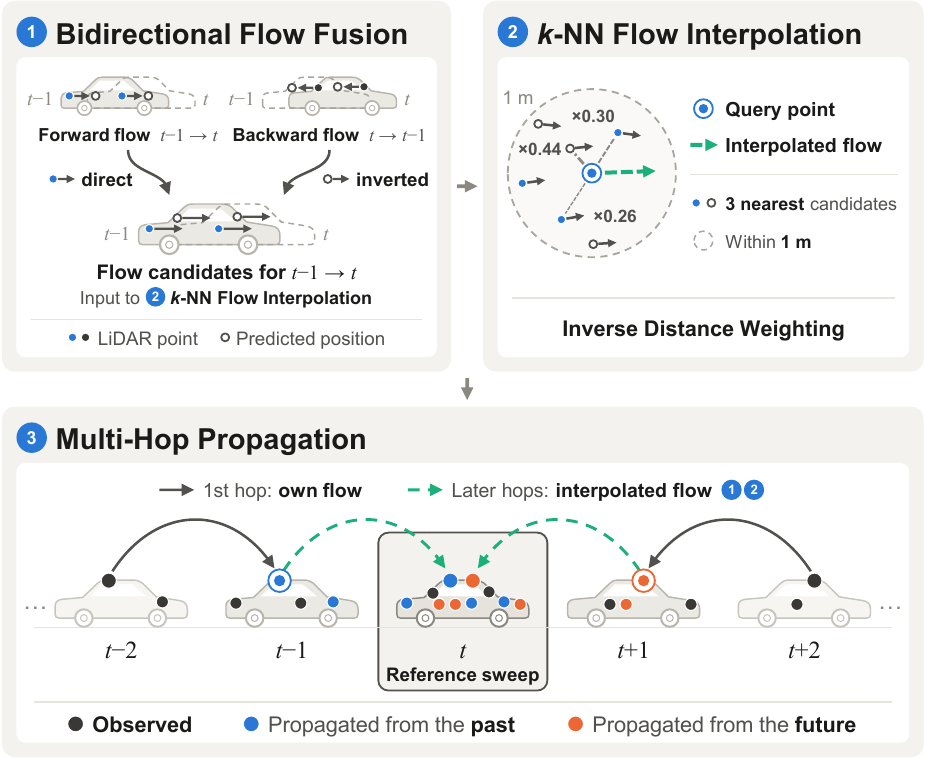}
    \caption{\textbf{Scene flow propagation.}
    (1) Forward and inverted backward flows are fused into flow candidates, (2) interpolated at each propagated point, and (3) applied hop by hop up to the reference sweep.
    This compensates moving points using only scene flow between adjacent sweeps, without semantic masks or boxes.}
    \label{fig:sceneflow_propagation}
\end{figure}

\paragraph{Scene flow propagation.}
Compensation transports each moving point from its own sweep to the reference sweep at time $t$, which can be many sweeps away, whereas scene flow relates only adjacent sweeps.
We therefore propagate it one sweep at a time and call each step a hop.
For the first hop, the point uses its own predicted flow.
For later hops, however, it no longer lies on an observed point, whereas the scene-flow model provides flow only at observed points.
Its flow for each later hop is thus interpolated from the flows of nearby points in three steps, as shown in \cref{fig:sceneflow_propagation}.

\emph{(1) Bidirectional flow fusion.}
For the hop from sweep $s$ to sweep $s{+}1$, we collect flow candidates $(\mathbf{p},\mathbf{u})$, each a position and a flow vector.
The flow of points propagated into sweep $s$ from earlier sweeps is interpolated from them.
Besides the forward flows of sweep $s$, each point $j$ of sweep $s{+}1$ provides another candidate from its backward flow $\mathbf{b}_j$, which makes them denser and the interpolation more stable.
Since $\mathbf{b}_j$ describes the same motion in the opposite direction and ends at $\widetilde{\mathbf{x}}_j+\mathbf{b}_j$, we invert it into a candidate that starts from this position and returns to $\widetilde{\mathbf{x}}_j$.
The resulting direct and inverted candidates are
\begin{equation}
  (\mathbf{p}, \mathbf{u}) =
  \begin{cases}
    (\widetilde{\mathbf{x}}_i,\; \mathbf{f}_i) & \text{direct}, \\
    (\widetilde{\mathbf{x}}_j + \mathbf{b}_j,\; -\mathbf{b}_j) & \text{inverted}.
  \end{cases}
  \label{eq:samples}
\end{equation}

The fused candidates are denser than those of either direction alone and also include surfaces that are visible in sweep $s{+}1$ but not in sweep $s$.

\emph{(2) $k$-NN flow interpolation.}
Let the query $\mathbf{q}$ be a point propagated into sweep $s$ from an earlier sweep.
We interpolate its flow $\widehat{\mathbf{f}}(\mathbf{q})$ from at most $k$ nearest candidates within radius $r$, denoted $\mathcal{N}(\mathbf{q})$, by inverse distance weighting
\begin{equation}
  \widehat{\mathbf{f}}(\mathbf{q}) = \sum_{n \in \mathcal{N}(\mathbf{q})} \alpha_n \mathbf{u}_n ,
  \qquad
  \alpha_n \propto \frac{1}{\lVert \mathbf{q} - \mathbf{p}_n \rVert_2} ,
  \label{eq:idw}
\end{equation}
where the weights $\alpha_n$ are normalized to sum to one.
The candidates contribute only flow vectors and add no points to the aggregate.
If no candidate lies within $r$, the point is dropped rather than kept at its uncompensated position.
This prevents points without nearby flow support from drifting and mitigates error accumulation over successive hops.

\emph{(3) Multi-hop propagation.}
Each moving point is carried hop by hop from its own sweep into the reference sweep at time $t$.
From the second hop onward, the point is first expressed in the coordinate frame of the next sweep, which gives the query $\mathbf{q}$, and shifted by the interpolated flow to $\mathbf{q}+\widehat{\mathbf{f}}(\mathbf{q})$.
Points from future sweeps are propagated backward in the same way, with the roles of forward and backward flows exchanged.
Static and ground points are also aligned to the reference sweep using ego-motion alone.
For feature targets, each point's teacher feature is sampled at its original position in the images of its own sweep, where the object was actually observed, and then placed in the voxel of its compensated position.
Finally, the motion-compensated points are voxelized into geometry and feature targets as in \cref{sec:overview}, without assigning semantic classes.

\subsection{Hierarchical Prototype-Based Reweighting}
\label{sec:rw}

With uniform weights $w_v=1$ in \cref{eq:base_loss}, less common feature patterns may be poorly distilled and less reliably matched by text queries at inference.
We therefore reweight each voxel according to how frequently its feature pattern occurs.
Since semantic class frequencies are unavailable in class-agnostic training, we estimate feature occurrence in the teacher feature space.

\paragraph{Hierarchical feature prototypes.}
We partition a random subset of teacher features into $K_{\mathrm{c}}$ coarse groups using spherical $k$-means and further partition each coarse group into $K_{\mathrm{f}}$ fine groups.
Each target $\mathbf{t}_v$ is assigned to its nearest coarse prototype and then to its nearest fine prototype within that group by cosine similarity.
We count these assignments over the entire training set, including repeated observations of the same surface, so that the counts reflect how often each pattern appears in the distillation loss.

\begin{table*}[t]
  \centering
  \caption{
    \textbf{Zero-shot occupancy prediction results on the Occ3D-nuScenes benchmark.}
    VFM denotes a vision foundation model.
    C/L: camera/LiDAR inputs at inference.
    3D Ann.: ground-truth 3D annotations (occupancy, boxes, or tracking IDs) used for training or supervision construction.
    mIoU averages 15 classes, excluding \emph{others} and \emph{other flat}, for all methods.
    FPS is measured on an RTX 4090.
    $^{*}$ denotes values recomputed from reported per-class IoUs and $^{\dagger}$ a retraining by AGO~\cite{li2025ago}.
    Best and second-best in the class-agnostic group are \textbf{bold} and \underline{underlined}.
    Our camera--LiDAR models achieve the highest mIoU and geometry IoU without 3D annotations, and Ours-DAOcc runs about 20$\times$ faster than ShelfGaussian.
  }
  \label{tab:main_comparison}

  \definecolor{occBarrier}{HTML}{FF7832}
  \definecolor{occBicycle}{HTML}{FFC0CB}
  \definecolor{occBus}{HTML}{FFFF00}
  \definecolor{occCar}{HTML}{0096F5}
  \definecolor{occConstruction}{HTML}{00FFFF}
  \definecolor{occMotorcycle}{HTML}{C8B400}
  \definecolor{occPedestrian}{HTML}{FF0000}
  \definecolor{occTrafficCone}{HTML}{FFF096}
  \definecolor{occTrailer}{HTML}{873C00}
  \definecolor{occTruck}{HTML}{A020F0}
  \definecolor{occDrivable}{HTML}{FF00FF}
  \definecolor{occSidewalk}{HTML}{4B004B}
  \definecolor{occTerrain}{HTML}{96F050}
  \definecolor{occManmade}{HTML}{E6E6FA}
  \definecolor{occVegetation}{HTML}{00AF00}

  \newcommand{\occClass}[2]{%
    \begin{tabular}[b]{@{}c@{}}
      \rotatebox{90}{\strut #1}\\[1.7pt]
      \textcolor{#2}{\rule{6pt}{6pt}}
    \end{tabular}%
  }

  \setlength{\tabcolsep}{2.5pt}
  \renewcommand{\arraystretch}{1.06}

  \resizebox{\textwidth}{!}{%
  \begin{tabular}{
    l|c|c|c|c|
    >{\columncolor{gray!15}}c|
    >{\columncolor{gray!15}}c|
    *{15}{r}|
    r
  }
    \toprule

    \raisebox{11pt}{\strut Method}
    & \raisebox{11pt}{\strut Image Backbone}
    & \raisebox{11pt}{\strut Image Size}
    & \raisebox{11pt}{\strut Mod.}
    & \raisebox{11pt}{\strut 3D Ann.}
    & \raisebox{11pt}{\strut Geom. IoU}
    & \raisebox{11pt}{\strut $\mathrm{mIoU}$}
    & \occClass{barrier}{occBarrier}
    & \occClass{bicycle}{occBicycle}
    & \occClass{bus}{occBus}
    & \occClass{car}{occCar}
    & \occClass{cons. veh.}{occConstruction}
    & \occClass{motorcycle}{occMotorcycle}
    & \occClass{pedestrian}{occPedestrian}
    & \occClass{traffic cone}{occTrafficCone}
    & \occClass{trailer}{occTrailer}
    & \occClass{truck}{occTruck}
    & \occClass{drive. surf.}{occDrivable}
    & \occClass{sidewalk}{occSidewalk}
    & \occClass{terrain}{occTerrain}
    & \occClass{manmade}{occManmade}
    & \occClass{vegetation}{occVegetation}
    & \raisebox{11pt}{\strut FPS} \\

    \midrule
    \multicolumn{23}{l}{
      \textit{Class-Dependent Semantic Supervision}
    } \\
    \midrule

    SelfOcc~\cite{huang2024selfocc}
    & R50 & 384 $\times$ 800 & C & No
    & 45.01 & 10.54$^{*}$
    & 0.15 & 0.66 & 5.46 & 12.54 & 0.00
    & 0.80 & 2.10 & 0.00 & 0.00 & 8.25
    & 55.49 & 26.30 & 26.54 & 14.22 & 5.60
    & -- \\

    OccNeRF~\cite{zhang2023occnerf}
    & R101 & 336 $\times$ 672 & C & No
    & 22.81 & 10.81$^{*}$
    & 0.83 & 0.82 & 5.13 & 12.49 & 3.50
    & 0.23 & 3.10 & 1.84 & 0.52 & 3.90
    & 52.62 & 20.81 & 24.75 & 18.45 & 13.19
    & -- \\

    VEON-L~\cite{zheng2024veon}
    & 2 $\times$ VFM & 512 $\times$ 1408 & C & Yes
    & -- & 17.07$^{*}$
    & 10.40 & 6.20 & 17.70 & 12.70
    & 8.50 & 7.60 & 6.50 & 5.50 & 8.20
    & 11.80 & 54.50 & 25.50 & 30.20 & 25.40
    & 25.40
    & 1.40 \\

    AGO~\cite{li2025ago}
    & R101 & 900 $\times$ 1600 & C & No
    & -- & 21.39
    & 6.75 & 6.43 & 14.00 & 22.82 & 5.57
    & 16.66 & 13.20 & 6.80 & 10.53 & 15.89
    & 71.48 & 34.48 & 41.37 & 29.33 & 25.66
    & -- \\

    ShelfOcc-STCOcc~\cite{boeder2026shelfocc}
    & R50 & 256 $\times$ 704 & C & No
    & 56.14 & 22.87
    & 13.98 & 11.36 & 25.27 & 25.80 & 7.25
    & 16.61 & 12.91 & 13.42 & 5.37 & 17.15
    & 68.01 & 34.66 & 42.73 & 25.63 & 22.89
    & -- \\

    LOcc-BEVDet~\cite{yu2025language}
    & R50 & 256 $\times$ 704 & C & Yes
    & -- & 23.00$^{*}$
    & 14.03 & 2.81 & 31.75 & 34.55
    & 7.52 & 3.94 & 8.99 & 3.64 & 3.04
    & 25.58 & 71.43 & 38.74 & 35.62
    & 32.61 & 30.68
    & 10.14 \\

    \midrule
    \multicolumn{23}{l}{
      \textit{Class-Agnostic Feature Supervision}
    } \\
    \midrule


    POP-3D~\cite{vobecky2023pop}$^{\dagger}$
    & R101 & 900 $\times$ 1600 & C & No
    & -- & 9.31$^{*}$
    & 0.02 & 0.46 & 1.83 & 4.87 & 0.00
    & 0.00 & 1.29 & 0.00 & 0.65 & 2.62
    & 55.90 & 9.99 & 25.17 & 15.75 & 21.11
    & -- \\

    LangOcc~\cite{boeder2025langocc}
    & R50 & 256 $\times$ 704 & C & No
    & 51.59 & 12.04$^{*}$
    & 2.70 & 7.20 & 5.80 & 13.90 & 0.50
    & 10.80 & 6.40 & \underline{8.70} & 3.20 & 11.00
    & 42.10 & 12.50 & \textbf{27.20} & 14.10 & 14.50
    & 3.21 \\

    GaussTR~\cite{jiang2025gausstr}
    & 2 $\times$ VFM & 504 $\times$ 896 & C & No
    & 44.54 & 13.89$^{*}$
    & 6.50 & 8.54 & 21.77 & 24.27 & 6.26
    & 15.48 & 7.94 & 1.86 & 6.10 & 17.16
    & 36.98 & 17.21 & 7.16 & 21.18 & 9.99
    & 0.43 \\

    ShelfGaussian C~\cite{zhao2026shelfgaussian}
    & 2 $\times$ VFM & 378 $\times$ 672 & C & Yes
    & 63.25 & 21.58$^{*}$
    & 2.96 & \underline{10.84} & 30.20 & 30.20 & 11.34
    & \underline{18.93} & 14.49 & 6.54 & 9.47 & 17.77
    & \underline{60.02} & 29.66 & 21.62 & 29.63 & 30.08
    & 0.62 \\

    ShelfGaussian C+L~\cite{zhao2026shelfgaussian}
    & 2 $\times$ VFM & 378 $\times$ 672 & C+L & Yes
    & 69.24 & 24.34$^{*}$
    & 3.08 & \textbf{11.80} & \underline{36.36} & \underline{31.40} & \textbf{14.71}
    & \textbf{21.04} & 18.57 & 6.62 & \textbf{14.44} & \underline{22.85}
    & 58.43 & 28.45 & 22.88 & 35.34 & 39.11
    & 0.57 \\

    \midrule

    \textbf{Ours-BEVDet}
    & R50 & 256 $\times$ 704 & C & No
    & 54.51 & 18.10
    & 8.28 & 5.67 & 25.46 & 23.14 & 6.35
    & 6.57 & 9.20 & 5.21 & 6.07 & 17.31
    & 59.52 & 28.08 & 20.55 & 24.09 & 25.97
    & 6.28 \\

    \textbf{Ours-TPVFormer}
    & R50 & 256 $\times$ 704 & C & No
    & 55.99 & 19.10
    & 9.32 & 6.65 & 29.02 & 23.54 & 6.12
    & 7.32 & 11.05 & 6.38 & 6.45 & 18.22
    & 59.27 & \underline{29.94} & 21.65 & 25.02 & 26.60
    & \underline{7.15} \\

    \textbf{Ours-ALOcc-3D}
    & R50 & 256 $\times$ 704 & C+L & No
    & \textbf{74.72} & \underline{24.93}
    & \underline{9.90} & 8.74 & 35.85 & 29.71 & 9.79
    & 6.42 & \underline{20.46} & 5.44 & 11.35 & \textbf{24.21}
    & \textbf{60.61} & \textbf{31.15} & \underline{26.72} & \underline{43.29} & \underline{50.37}
    & 4.16 \\

    \textbf{Ours-DAOcc}
    & R50 & 256 $\times$ 704 & C+L & No
    & \underline{72.45} & \textbf{28.78}
    & \textbf{15.02} & 10.77 & \textbf{36.60} & \textbf{34.63} & \underline{14.48}
    & 18.62 & \textbf{33.25} & \textbf{12.15} & \underline{13.20} & 22.19
    & 58.75 & 28.67 & 24.26 & \textbf{50.45} & \textbf{58.66}
    & \textbf{11.24} \\
    
    \bottomrule
  \end{tabular}
  }
\end{table*}

\paragraph{Occurrence-based weights.}
Let $n_{cf}$ denote the number of targets assigned to fine prototype $f$ within coarse group $c$, with $n_c=\sum_f n_{cf}$ and $N=\sum_c n_c$.
The empirical occurrence probabilities $p_c$ of coarse group $c$ and $p_{f\mid c}$ of fine prototype $f$ within that group are
\begin{equation}
p_c=\frac{n_c}{N},
\qquad
p_{f\mid c}=\frac{n_{cf}}{n_c}.
\label{eq:frequency}
\end{equation}
We rebalance the two levels independently as
\begin{equation}
q_c\propto p_c^{\,1-\lambda_{\mathrm{c}}},
\qquad
q_{f\mid c}\propto p_{f\mid c}^{\,1-\lambda_{\mathrm{f}}},
\label{eq:rebalanced}
\end{equation}
where $q_c$ and $q_{f\mid c}$ are normalized over prototypes with at least one assigned target.
The hyperparameters $\lambda_{\mathrm{c}}$ and $\lambda_{\mathrm{f}}$ control the reweighting strength at the coarse and fine levels.
At each level, $\lambda=0$ leaves the empirical distribution unchanged, $\lambda=1$ gives all prototypes equal total influence, and $\lambda>1$ further emphasizes rare ones.
The weight of prototype pair $(c,f)$ is then defined as
\begin{equation}
w_{cf}=\frac{q_c\, q_{f\mid c}}{p_c\, p_{f\mid c}}.
\label{eq:hierarchical_weight}
\end{equation}
With this importance weighting, the distillation loss effectively follows the distribution $q_c\,q_{f\mid c}$ rather than $p_c\,p_{f\mid c}$.
Unlike flat prototype weighting, which applies a single reweighting strength to one level of prototypes, this formulation separately controls balance among coarse groups and among fine patterns within each group.
The prototypes and weights are computed offline and fixed during training.

\paragraph{Weighted distillation.}
Each voxel $v\in\mathcal{V}_{\mathrm{feat}}$ receives the weight $w_v=w_{cf}$ of the prototype pair assigned to its target $\mathbf{t}_v$, which enters the feature loss in \cref{eq:base_loss}.
Normalizing by the sum of the weights makes the feature loss invariant to uniform scaling of the weights, while $\beta$ controls its relative contribution to the overall training objective.

\section{Experiments}
\label{sec:experiments}

\subsection{Dataset and Metrics}
We conduct experiments on the Occ3D-nuScenes benchmark~\cite{caesar2020nuscenes,tian2023occ3d}, with 700 scenes for training and 150 for validation, and use its occupancy annotations only for evaluation.
The annotated volume spans $[-40, 40]\times[-40, 40]\times[-1, 5.4]$\,m with 0.4\,m voxels, forming a $200\times200\times16$ grid.
Following the benchmark protocol, we evaluate within the camera visibility mask, measuring geometry by the IoU of occupied voxels and semantics by $\mathrm{mIoU}$.
As in prior work~\cite{zhang2023occnerf,li2025ago,boeder2026shelfocc}, $\mathrm{mIoU}$ is computed over 15 classes, excluding the ambiguous classes \emph{others} and \emph{other flat}.
We also report two subset metrics, \emph{Dynamic}, the mIoU over the eight movable classes (\ie, pedestrian and the seven vehicle classes), and \emph{Tail}, the mIoU over the three rarest classes (\ie, bicycle, motorcycle, and traffic cone).

\subsection{Implementation Details}
\label{sec:implementation}

\paragraph{Supervision Construction.}
We aggregate $S_{\mathrm{tgt}}=40$ LiDAR sweeps, the reference sweep with its 20 preceding and 19 following sweeps.
We use pretrained TerraSeg~\cite{lentsch2026terraseg} for ground segmentation and DeltaFlow~\cite{zhang2026deltaflow} from SynFlow~\cite{zhang2026synflow} for scene flow estimation.
Frozen DINOv2 ViT-B/14~\cite{oquab2023dinov2} provides visual feature targets, reduced to $D=256$ dimensions by PCA.
We set $\tau=0.05$\,m, $k=3$, and $r=1$\,m for FMC, and $K_{\mathrm{c}}=100$, $K_{\mathrm{f}}=10$, and $(\lambda_{\mathrm{c}},\lambda_{\mathrm{f}})=(0.5,2)$ for HRW.

\paragraph{Network Architectures.}
To test whether our supervision generalizes across architectures, we train two camera-only and two camera--LiDAR networks on it, replacing their heads with the two heads of \cref{sec:overview}.
All encode six $256\times704$ images with a ResNet-50~\cite{he2016deep} backbone and cover voxel-based, tri-plane, and BEV representations.
The camera-only BEVDet~\cite{huang2021bevdet} and TPVFormer~\cite{huang2023tri} take only the current images.
Of the camera--LiDAR networks, ALOcc-3D~\cite{chen2025alocc} also takes the current LiDAR sweep as projected sparse depth, with the previous images for stereo depth and 16 past voxel features.
DAOcc~\cite{yang2025daocc}, used for all ablations, also encodes the $S_{\mathrm{in}}=10$ most recent sweeps with SECOND~\cite{yan2018second} and is trained without its box-supervised detection branch.

\paragraph{Training Setup.}
We train all networks for 12 epochs with AdamW and $\beta=2$ on four NVIDIA RTX PRO 6000 GPUs.
DAOcc uses a learning rate of $2\times10^{-4}$ and an effective batch size of 8, and the other networks follow their original settings.
All network and training details are listed in the supplementary material.
Within each architecture, all compared settings share the same training configuration.

\subsection{Main Results}
\label{sec:comparison}

\paragraph{Comparison with prior methods.}
\Cref{tab:main_comparison} reports geometry IoU, $\mathrm{mIoU}$, per-class IoU, and FPS, grouping methods by their dependence on semantic classes during supervision construction and training.
For each method, it also lists the image backbone, input resolution and modality (camera only or camera--LiDAR), and use of 3D annotations, which differ widely across methods.

We first compare methods with the same input modality.
Among camera-only methods, our supervision reaches $18.10\%$ and $19.10\%$ $\mathrm{mIoU}$ with BEVDet and TPVFormer, exceeding the class-agnostic POP-3D, LangOcc, and GaussTR by more than $4$ points.
The camera-only ShelfGaussian is higher at $21.58\%$, but it uses two VFMs and box annotations.
Camera-only methods with class-dependent supervision, such as AGO, ShelfOcc, and LOcc, still achieve higher $\mathrm{mIoU}$, as they are trained with explicit class labels, and LOcc also uses 3D annotations.
Among camera--LiDAR methods, our supervision surpasses ShelfGaussian with both DAOcc and ALOcc-3D, by $4.44$ and $0.59$ points in $\mathrm{mIoU}$ and by $3.21$ and $5.48$ points in geometry IoU, without using 3D annotations.

With DAOcc, our method achieves the best overall result.
Its $28.78\%$ $\mathrm{mIoU}$ is the highest among all compared methods, including those requiring semantic classes during training, and its geometry IoU of $72.45\%$ is higher than all prior methods.
It outperforms ShelfGaussian with a lighter ResNet-50 backbone instead of two VFMs and without its 3D annotations.
The lighter backbone also speeds up inference.
Ours-DAOcc runs at 11.24 FPS on a single RTX 4090, about $20\times$ faster than ShelfGaussian, as it requires no foundation model online.

\begin{figure}[t]
  \centering
  \includegraphics[width=\columnwidth]{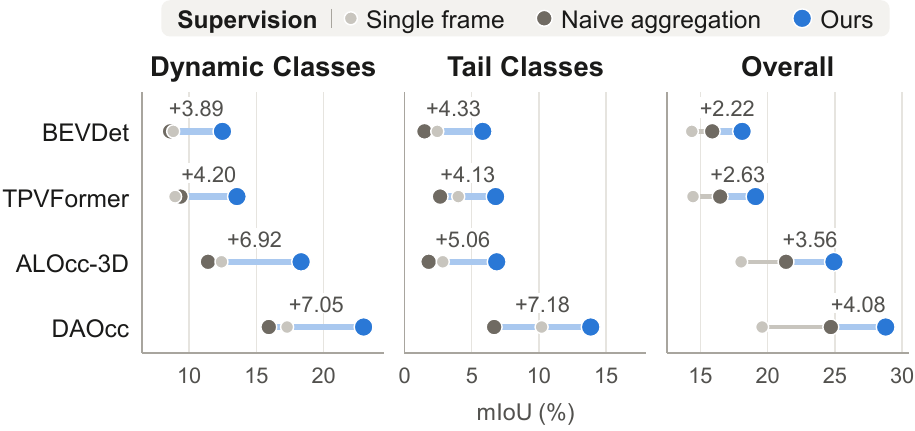}
  \caption{\textbf{Effect of supervision across architectures.}
  Single frame uses the reference sweep only, naive aggregation adds ego-aligned sweeps with uniform distillation, and ours further applies FMC and HRW.
  Numbers are gains of ours over naive aggregation, which lowers the Tail score on every network, whereas ours is the best on every metric.
  }
  \label{fig:supervision}
\end{figure}

\paragraph{Effect across networks.}
To verify that the benefit of our supervision is not specific to one network, \Cref{fig:supervision} compares three supervision settings on all four networks.
Single frame uses the reference sweep only, naive aggregation (\ie, w/o FMC \& HRW) adds ego-aligned sweeps with uniform distillation, and ours further applies FMC and HRW.
On every network, naive aggregation raises $\mathrm{mIoU}$ over single frame but lowers the Tail score, and it also lowers the Dynamic score on three of the four networks, consistent with ghosting and class imbalance.
Ours reverses both trends, improving Dynamic by $3.89$ to $7.05$ points and Tail by $4.13$ to $7.18$ points over naive aggregation on every network, together with $\mathrm{mIoU}$.

\begin{figure*}[t]
\centering
 \includegraphics[width=0.99\textwidth]{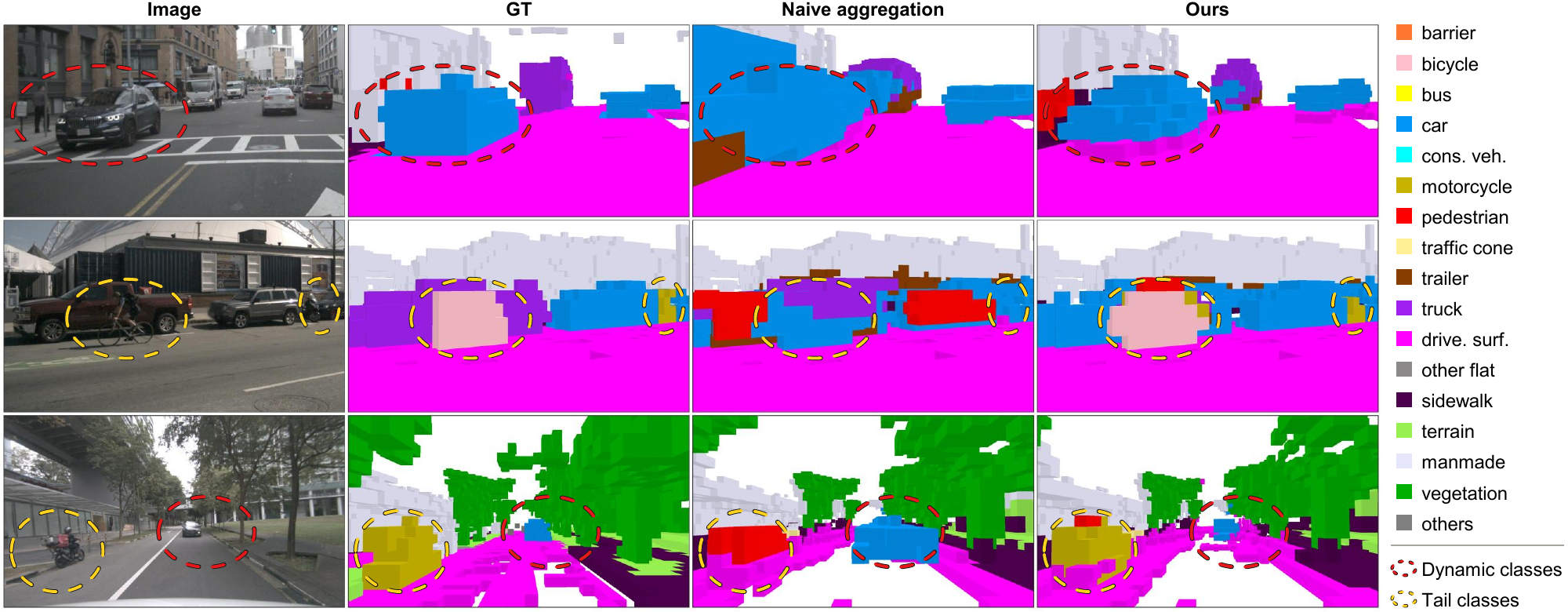}
\caption{\textbf{Example predictions on Occ3D-nuScenes.}
Predictions of networks trained with naive aggregation and with ours are shown with the input image and ground truth.
Red and yellow circles mark dynamic and tail classes, respectively.
Naive aggregation enlarges moving objects with ghosting and mislabels tail classes, whereas ours reduces the ghosting and recovers bicycle and motorcycle.}
\label{fig:qualitative_occupancy}
\end{figure*}

\paragraph{Qualitative results.}
\Cref{fig:qualitative_occupancy} compares the predictions of networks trained with naive aggregation and with ours on selected validation scenes.
With naive aggregation, moving cars are elongated along their motion (red), and a bicycle and motorcycles are labeled as more frequent classes such as car, truck, or pedestrian (yellow).
Ours yields object extents closer to the ground truth and recovers these tail classes, in line with the gains in Dynamic and Tail.

\subsection{Ablation Studies}

\paragraph{Effect of FMC and HRW.} 
To evaluate the contribution of each module, we enable FMC and HRW separately and jointly on top of naive aggregation with DAOcc, as shown in \cref{tab:component_ablation}.
Each module mainly targets its own problem, as FMC improves Dynamic by $4.39$ points and HRW improves Tail by $5.85$ points.
Combining them gives the best result on every metric, with each gain exceeding the sum of the individual gains.
In particular, adding HRW raises Tail by $7.16$ points over FMC only but by $5.85$ points over naive aggregation, suggesting that reweighting is more effective when the targets are temporally aligned.

\begin{table}[t]
\centering
\caption{\textbf{Effect of FMC and HRW.}
\textcolor{green!50!black}{Gains} are relative to the first row, naive aggregation.
FMC and HRW mainly improve the Dynamic and Tail scores, respectively, and their combination is the best on every metric.}
\label{tab:component_ablation}
\small
\setlength{\tabcolsep}{5pt}
\begin{tabular}{@{}cc r@{\,}l r@{\,}l r@{\,}l@{}}
\toprule
FMC & HRW & \multicolumn{2}{c}{Dynamic $\uparrow$} & \multicolumn{2}{c}{Tail $\uparrow$} & \multicolumn{2}{c@{}}{mIoU $\uparrow$} \\
\midrule
-- & -- & 15.92 & & 6.67 & & 24.70 & \\
$\checkmark$ & -- & 20.31 & \textcolor{green!50!black}{(+4.39)} & 6.69 & \textcolor{green!50!black}{(+0.02)} & 27.14 & \textcolor{green!50!black}{(+2.44)} \\
-- & $\checkmark$ & 18.31 & \textcolor{green!50!black}{(+2.39)} & 12.52 & \textcolor{green!50!black}{(+5.85)} & 26.08 & \textcolor{green!50!black}{(+1.38)} \\
$\checkmark$ & $\checkmark$ & \textbf{22.97} & \textcolor{green!50!black}{(+7.05)} & \textbf{13.85} & \textcolor{green!50!black}{(+7.18)} & \textbf{28.78} & \textcolor{green!50!black}{(+4.08)} \\
\bottomrule
\end{tabular}
\end{table}

\paragraph{Effect of hierarchical prototypes.}
\Cref{tab:reweighting} examines the hierarchical design of HRW by comparing it with uniform distillation and flat prototype weighting on top of FMC.
Flat prototype weighting clusters the teacher features at a single level, into either 100 or 1000 prototypes, which match the number of coarse prototypes and the total number of prototypes in HRW, and applies one reweighting strength to all of them.
It raises Tail by 2.13 and 2.56 points, respectively, far below the 7.16 points of HRW, which also gives the highest mIoU even against the flat variant with the same number of prototypes.
We attribute this difference to the separate control of the two levels in \cref{eq:rebalanced}.
With a weaker strength at the coarse level than at the fine level, HRW only partially rebalances coarse feature groups while strongly emphasizing rare patterns within each group, a distinction that a single flat level cannot make.

\begin{table}[t]
\centering
\caption{
\textbf{Effect of hierarchical prototypes.}
\textcolor{green!50!black}{Gains} are relative to uniform weighting. Flat prototypes raise the Tail score by at most 2.56 points, whereas hierarchical prototypes raise it by 7.16 points and give the highest mIoU.}
\label{tab:reweighting}
\small
\setlength{\tabcolsep}{5pt}
\begin{tabular}{@{}l c r@{\,}l r@{\,}l@{}}
\toprule
Weighting & \#Proto. & \multicolumn{2}{c}{Tail $\uparrow$} & \multicolumn{2}{c@{}}{mIoU $\uparrow$} \\
\midrule
Uniform & -- & 6.69 & & 27.14 & \\
Flat & 100 & 8.82 & \textcolor{green!50!black}{(+2.13)} & 26.99 & ($-$0.15) \\
Flat & 1000 & 9.25 & \textcolor{green!50!black}{(+2.56)} & 27.86 & \textcolor{green!50!black}{(+0.72)} \\
Hierarchical (Ours) & 100\,$\times$\,10 & \textbf{13.85} & \textcolor{green!50!black}{(+7.16)} & \textbf{28.78} & \textcolor{green!50!black}{(+1.64)} \\
\bottomrule
\end{tabular}
\end{table}

\paragraph{Effect of FMC on moving-object geometry.}
We further examine whether FMC removes ghosting while keeping the coverage of aggregation by measuring the geometry of moving-object regions in the geometry targets and the predictions of networks trained on them (\cref{tab:geometry}).
The regions are defined from ground-truth object trajectories, which are used only for this evaluation, and the networks use uniform distillation to isolate the effect of FMC.
Single frame yields high precision but low recall, whereas naive aggregation raises recall at the cost of precision, which reflects ghosting.
FMC restores the precision of the targets from $56.79\%$ to $91.16\%$ while retaining most of the recall, giving the highest IoU in both the targets and the predictions, with gains of $14.27$ and $17.90$ points over naive aggregation.

\begin{table}[t]
\centering
\caption{\textbf{Effect of FMC on moving-object geometry.}
Geometry targets are evaluated on the training set, and predictions of the networks trained on them on the validation set.
P/R: precision/recall.
Best and second-best scores are \textbf{bold} and \underline{underlined}.
FMC retains most of the recall of naive aggregation at much higher precision, giving the highest IoU for both targets and predictions.}
\label{tab:geometry}
\small
\setlength{\tabcolsep}{3.2pt}
\begin{tabular}{@{}lcccccc@{}}
\toprule
& \multicolumn{3}{c}{Targets (train)} & \multicolumn{3}{c@{}}{Predictions (val)} \\
\cmidrule(lr){2-4} \cmidrule(l){5-7}
Supervision & P $\uparrow$ & R $\uparrow$ & IoU $\uparrow$ & P $\uparrow$ & R $\uparrow$ & IoU $\uparrow$ \\
\midrule
Single frame & \textbf{99.28} & 16.44 & 16.42 & \textbf{95.35} & 28.78 & 28.38 \\
Naive aggregation & 56.79 & \textbf{59.18} & \underline{40.81} & 57.94 & \textbf{85.60} & \underline{52.80} \\
+ FMC & \underline{91.16} & \underline{58.19} & \textbf{55.08} & \underline{84.66} & \underline{81.09} & \textbf{70.70} \\
\bottomrule
\end{tabular}
\end{table}

\section{Conclusion}
\label{sec:conclusion}

We presented two methods that rectify temporally aggregated class-agnostic supervision for self-supervised open-vocabulary 3D occupancy prediction without manual 3D annotations or semantic class assignments.
Flow-based motion compensation brings moving points to a common time before aggregation, leaving far less ghosting in the targets, while hierarchical prototype-based reweighting gives rare feature patterns a larger share of distillation.
The rectified supervision benefits camera-only and camera--LiDAR networks, especially on dynamic and tail classes that naive aggregation degrades, and its strongest model exceeds the best prior class-agnostic method in both accuracy and speed.

These results suggest that, in class-agnostic open-vocabulary occupancy, the quality of the supervision matters as much as the network or the foundation model used at inference.
Since both methods operate offline and require no annotation, dense supervision can be built from newly collected driving sequences and applied to existing networks without additional inference cost.

Our approach also has limitations.
Because motion compensation propagates points over many sweeps with interpolated flow, errors can accumulate for distant sweeps and fast-moving objects.
Open-vocabulary recognition also depends on how well the teacher features align with text, and road-related classes such as drivable surface and sidewalk remain below class-dependent methods.

\section*{LLM Usage Statement}
We used Claude (Anthropic) and ChatGPT (OpenAI) to assist with manuscript editing, table formatting, figure refinement based on our own designs and results, and consistency checking. All methodological contributions, experiments, and reported results are our own.
We reviewed and verified the manuscript and take full responsibility for its content.

{
    \small
    \bibliographystyle{ieeenat_fullname}
    \bibliography{reference}
}

\clearpage
\twocolumn[%
  \begin{center}
    {\Large\bfseries Supplementary Material\par}
  \end{center}
  \vspace{1em}
]
\appendix

\counterwithin{table}{section}
\counterwithin{figure}{section}
\counterwithin{equation}{section}
\renewcommand{\thetable}{\thesection\arabic{table}}
\renewcommand{\thefigure}{\thesection\arabic{figure}}
\renewcommand{\theequation}{\thesection\arabic{equation}}

\renewcommand{\theHtable}{supp.\thesection.\arabic{table}}
\renewcommand{\theHfigure}{supp.\thesection.\arabic{figure}}
\renewcommand{\theHequation}{supp.\thesection.\arabic{equation}}

In this supplementary material, we first describe additional implementation details in Sec.~\ref{app:implementation}.
Following that, Sec.~\ref{app:quantitative} presents additional ablations and analysis of flow-based motion compensation (FMC) and hierarchical prototype-based reweighting (HRW), together with per-class results.
Finally, Sec.~\ref{app:qualitative} provides more qualitative results.
A video of the predictions over entire sequences is attached as a separate file.

\section{Additional Implementation Details}
\label{app:implementation}

\subsection{Network and Training Details}
\label{app:network}

\paragraph{Training Setup.}
As stated in the main paper, all networks are trained for 12 epochs with AdamW and $\beta = 2$, and DAOcc uses a learning rate of $2 \times 10^{-4}$.
All networks use an effective batch size of 8 and a weight decay of $0.01$.
For DAOcc, the learning rate is warmed up linearly over the first 1{,}000 iterations and then follows a cosine decay that reaches $1.0 \times 10^{-4}$ at the end of training, and the image backbone uses a ten times lower learning rate.
For BEVDet and TPVFormer, the learning rate is warmed up to a peak of $3 \times 10^{-4}$ over the first 1.25 epochs and then follows a cosine decay that reaches $1.7 \times 10^{-4}$ at the end of training.
ALOcc-3D uses a learning rate of $2 \times 10^{-4}$, lowered to $2 \times 10^{-5}$ for the image backbone, with a linear warm-up.

\paragraph{Network Architectures.}
In every network, we replace the semantic prediction head with the geometry head and the feature head, and the semantic losses with the geometry loss and the feature loss.
The rest of the architecture is kept.
BEVDet is the single-frame variant used in LOcc.
TPVFormer uses a three-layer TPV encoder whose $100 \times 100 \times 8$ planes are upsampled to the $200 \times 200 \times 16$ voxel grid.
Both are trained without depth supervision.
ALOcc-3D keeps its stereo depth estimation, the fusion of 16 past voxel features, and its auxiliary depth loss, which is computed from the input LiDAR depth.
DAOcc is trained without its detection branch, as stated in the main paper.

\paragraph{Prediction Heads.}
For BEVDet, TPVFormer, and ALOcc-3D, each head consists of two 3D convolutions applied to the voxel features.
DAOcc predicts from BEV features, where each head is a two-layer MLP that outputs all 16 height bins of a BEV cell at once.
The feature head outputs embeddings of $D = 256$ dimensions, which are $\ell_2$-normalized.
At inference, a voxel is classified as occupied when its predicted probability is at least $0.5$.

\paragraph{Inference Speed.}
FPS is measured on a single RTX 4090 with a batch size of 1 in FP32, without mixed precision.
We discard 50 warm-up frames, time the following 200 frames, and average over three runs.
The timing covers the network forward pass and the text-query readout, and excludes data loading and preprocessing.
For prior methods, FPS is reported for those that we could run with their official code on the same hardware, and the others are marked with -- in Tab.~1 of the main paper.
When no trained checkpoint is available, we time the released architecture with initialized weights.

\subsection{Supervision Construction}
\label{app:supervision}

\paragraph{Temporal Aggregation.}
We subsample the 20\,Hz LiDAR sweeps of nuScenes to 10\,Hz, so the $S_\mathrm{tgt} = 40$ aggregated sweeps span about 3.9\,s, from 2.0\,s before to 1.9\,s after the reference sweep.
When fewer preceding or following sweeps exist near the start or end of a scene, the window is shifted so that it still contains 40 sweeps of the same scene.

\paragraph{Teacher Features.}
Camera images are sampled at 5\,Hz, and each sweep is paired with the temporally nearest image of each camera, within 100\,ms.
The frozen DINOv2 ViT-B/14 with registers processes the images at $882 \times 1568$, which yields a $63 \times 112$ patch feature map.
Each LiDAR point is projected onto the image using the calibration and the ego poses of both timestamps, and its feature is bilinearly sampled from the patch map.
Points that are occluded in the camera view receive no feature.
The PCA that reduces the features from 768 to $D = 256$ dimensions is fit once on patch features of the training images.

\paragraph{Voxel Targets.}
Point features that fall into the same voxel are first averaged within each sweep and then averaged across sweeps with equal weights, followed by $\ell_2$ normalization, so that sweeps with more points do not dominate the target.
For free space, rays are cast from the sensor origin of each sweep to its measured points, and the voxels traversed before each endpoint are marked as free.
These rays always use the measured endpoints, and no rays are cast toward motion-compensated positions.
Occupied voxels take priority over free ones, and voxels that are neither remain unobserved and are excluded from supervision.

\paragraph{Prototypes for HRW.}
\label{app:hrw}
The random subset used for spherical $k$-means contains five million feature targets sampled uniformly from the training set, and $k$-means is run for 25 iterations.
The occurrence counts are then obtained by assigning all feature targets of the training set to the resulting prototypes.

\subsection{Text Queries and Evaluation Protocol}
\label{app:queries}

\begin{table}[t]
    \centering
    \footnotesize
    \caption{
        \textbf{Text queries of each class.}
        A class is scored by the maximum similarity over its queries.
    }
    \label{tab:queries}
    \begin{tabular}{@{}lp{0.58\linewidth}@{}}
        \toprule
        Class & Text Queries \\
        \midrule
        barrier              & barrier, concrete barrier \\
        bicycle              & bicycle \\
        bus                  & bus, bendy bus, rigid bus \\
        car                  & car, sedan, SUV, van \\
        construction vehicle & construction vehicle, crane \\
        motorcycle           & motorcycle, vespa, scooter \\
        pedestrian           & pedestrian, person \\
        traffic cone         & traffic cone \\
        trailer              & trailer, delivery trailer, truck trailer \\
        truck                & truck, lorry, semi-tractor \\
        drivable surface     & road \\
        sidewalk             & sidewalk \\
        terrain              & terrain, grass, gravel \\
        manmade              & building, wall, sign, fence, pole, guard rail \\
        vegetation           & vegetation, bushes, trees \\
        \bottomrule
    \end{tabular}
\end{table}

\paragraph{Text Queries.}
Table~\ref{tab:queries} lists the 38 text queries used for the 15 evaluated classes.
No queries are defined for \textit{others} and \textit{other flat}.
The score of class $m$ at voxel $v$ is the highest cosine similarity between the predicted embedding $\mathbf{z}_v$ and the text embeddings $\mathcal{E}_m$ of its queries,
\begin{equation}
    s_m(v) = \max_{\mathbf{e} \in \mathcal{E}_m} \cos(\mathbf{z}_v, \mathbf{e}),
\end{equation}
and each occupied voxel is assigned the class with the highest score.

\paragraph{Evaluation Protocol.}
For prior methods that report mIoU over 17 classes, we recompute it over the same 15 classes from their reported per-class IoUs.
These values are marked with $\ast$ in Tab.~1 of the main paper.

\section{Additional Quantitative Results}
\label{app:quantitative}

\subsection{Comparison of Motion Handling Strategies}
\label{app:motion_handling}

\begin{table}[t]
    \centering
    \caption{
        \textbf{Comparison of motion handling strategies.}
        Geometry targets are evaluated on the training set, as in Tab.~4 of the main paper.
        P/R: precision/recall.
        GT boxes use 3D annotations and serve as an oracle (gray).
        The better score of the other two strategies is \textbf{bold}.
        FMC stays close to the oracle on moving-object regions.
    }
    \label{tab:motion_handling}
    \newcommand{\gr}[1]{\textcolor{gray}{#1}}
    \small
    \begin{tabular}{@{}llccc@{}}
        \toprule
        Region & Strategy & P\,$\uparrow$ & R\,$\uparrow$ & IoU\,$\uparrow$ \\
        \midrule
        All    & Semantic masks & 95.05 & 62.47 & 60.50 \\
               & FMC (Ours)     & \textbf{95.53} & \textbf{64.26} & \textbf{62.38} \\
               & \gr{GT boxes}  & \gr{95.70} & \gr{64.63} & \gr{62.81} \\
        \midrule
        Static & Semantic masks & \textbf{95.94} & 63.47 & 61.81 \\
               & FMC (Ours)     & 95.83 & \textbf{64.57} & \textbf{62.81} \\
               & \gr{GT boxes}  & \gr{95.85} & \gr{64.74} & \gr{62.97} \\
        \midrule
        Moving & Semantic masks & 80.06 & 50.29 & 44.70 \\
               & FMC (Ours)     & \textbf{91.16} & \textbf{58.19} & \textbf{55.08} \\
               & \gr{GT boxes}  & \gr{93.11} & \gr{60.92} & \gr{58.29} \\
        \bottomrule
    \end{tabular}
\end{table}

FMC handles moving objects with scene flow, whereas prior methods rely on semantic masks~\cite{boeder2026shelfocc} or annotated 3D boxes~\cite{zheng2024veon,yu2025language,zhao2026shelfgaussian}.
We compare the three strategies on the same $S_\mathrm{tgt} = 40$ sweeps by evaluating their geometry targets on all 28{,}130 training samples within the camera visibility mask, following Tab.~4 of the main paper.
For semantic masks, we follow the static--dynamic separation of ShelfOcc.
Grounding DINO~\cite{liu2024grounding} and SAM~\cite{kirillov2023segment} produce masks of the eight movable classes in the images, and the LiDAR points of the 39 non-reference sweeps that project into a mask are removed before the remaining points are aggregated with ego-motion.
For GT boxes, the points inside the annotated 3D boxes of each sweep are collected per instance and moved to the box of the same instance in the reference sweep, with boxes interpolated between annotated keyframes, while all other points are aggregated with ego-motion.
Both variants keep all points of the reference sweep and share the rest of our pipeline.
Moving regions are those covered by objects whose ground-truth trajectories reach at least 1\,m/s, and static regions are those without object motion.
Unobserved targets at occupied ground-truth voxels count as false negatives.

\definecolor{occBarrier}{HTML}{FF7832}
\definecolor{occBicycle}{HTML}{FFC0CB}
\definecolor{occBus}{HTML}{FFFF00}
\definecolor{occCar}{HTML}{0096F5}
\definecolor{occConstruction}{HTML}{00FFFF}
\definecolor{occMotorcycle}{HTML}{C8B400}
\definecolor{occPedestrian}{HTML}{FF0000}
\definecolor{occTrafficCone}{HTML}{FFF096}
\definecolor{occTrailer}{HTML}{873C00}
\definecolor{occTruck}{HTML}{A020F0}
\definecolor{occDrivable}{HTML}{FF00FF}
\definecolor{occSidewalk}{HTML}{4B004B}
\definecolor{occTerrain}{HTML}{96F050}
\definecolor{occManmade}{HTML}{E6E6FA}
\definecolor{occVegetation}{HTML}{00AF00}
\providecommand{\occClass}[2]{%
  \begin{tabular}[b]{@{}c@{}}
    \rotatebox{90}{\strut #1}\\[1.7pt]
    \textcolor{#2}{\rule{6pt}{6pt}}
  \end{tabular}%
}

\begin{table*}[t]
  \centering
  \caption{
      \textbf{Per-class results across architectures.}
      Per-class IoU of the three supervision settings in Fig.~4 of the main paper.
      The best score of each network is \textbf{bold}.
  }
  \label{tab:per_class_networks}

  \setlength{\tabcolsep}{2.5pt}
  \renewcommand{\arraystretch}{1.06}

  \resizebox{\textwidth}{!}{%
  \begin{tabular}{
    l|l|
    >{\columncolor{gray!15}}c|
    >{\columncolor{gray!15}}c|
    >{\columncolor{gray!15}}c|
    *{15}{r}
  }
    \toprule

    \raisebox{11pt}{\strut Network}
    & \raisebox{11pt}{\strut Supervision}
    & \raisebox{11pt}{\strut $\mathrm{mIoU}$}
    & \raisebox{11pt}{\strut Dynamic}
    & \raisebox{11pt}{\strut Tail}
    & \occClass{barrier}{occBarrier}
    & \occClass{bicycle}{occBicycle}
    & \occClass{bus}{occBus}
    & \occClass{car}{occCar}
    & \occClass{cons. veh.}{occConstruction}
    & \occClass{motorcycle}{occMotorcycle}
    & \occClass{pedestrian}{occPedestrian}
    & \occClass{traffic cone}{occTrafficCone}
    & \occClass{trailer}{occTrailer}
    & \occClass{truck}{occTruck}
    & \occClass{drive. surf.}{occDrivable}
    & \occClass{sidewalk}{occSidewalk}
    & \occClass{terrain}{occTerrain}
    & \occClass{manmade}{occManmade}
    & \occClass{vegetation}{occVegetation} \\

    \midrule
     & Single frame
    & 14.36 & 8.81 & 2.44
    & 6.89 & 0.31 & 17.92 & 15.82 & 5.79
    & 3.42 & 7.36 & 3.58 & 5.68 & 14.20
    & 46.69 & 22.87 & 16.99 & 23.98 & 23.94 \\

    BEVDet & Naive aggregation
    & 15.88 & 8.58 & 1.49
    & 7.95 & 0.00 & 19.01 & 15.88 & 5.48
    & 0.11 & 8.59 & 4.36 & 5.22 & 14.38
    & 59.32 & \textbf{28.16} & 19.79 & \textbf{24.09} & 25.86 \\

     & \textbf{Ours}
    & \textbf{18.10} & \textbf{12.47} & \textbf{5.82}
    & \textbf{8.28} & \textbf{5.67} & \textbf{25.46} & \textbf{23.14} & \textbf{6.35}
    & \textbf{6.57} & \textbf{9.20} & \textbf{5.21} & \textbf{6.07} & \textbf{17.31}
    & \textbf{59.52} & 28.08 & \textbf{20.55} & \textbf{24.09} & \textbf{25.97} \\
    \midrule
     & Single frame
    & 14.45 & 8.95 & 4.00
    & 7.48 & 1.95 & 18.09 & 15.28 & 4.52
    & 6.24 & 7.65 & 3.81 & 4.66 & 13.17
    & 44.34 & 23.08 & 17.96 & 23.52 & 24.97 \\

    TPVFormer & Naive aggregation
    & 16.47 & 9.35 & 2.64
    & 8.60 & 0.09 & 19.29 & 16.06 & \textbf{6.39}
    & 3.75 & 9.19 & 4.10 & 5.68 & 14.38
    & 58.80 & 29.02 & 20.35 & 24.47 & \textbf{26.85} \\

     & \textbf{Ours}
    & \textbf{19.10} & \textbf{13.55} & \textbf{6.78}
    & \textbf{9.32} & \textbf{6.65} & \textbf{29.02} & \textbf{23.54} & 6.12
    & \textbf{7.32} & \textbf{11.05} & \textbf{6.38} & \textbf{6.45} & \textbf{18.22}
    & \textbf{59.27} & \textbf{29.94} & \textbf{21.65} & \textbf{25.02} & 26.60 \\
    \midrule
     & Single frame
    & 18.03 & 12.40 & 2.85
    & 8.35 & 0.00 & 27.11 & 20.42 & 5.29
    & 1.11 & 16.83 & \textbf{7.43} & 10.12 & 18.29
    & 28.86 & 20.10 & 18.89 & 40.74 & 46.93 \\

    ALOcc-3D & Naive aggregation
    & 21.37 & 11.40 & 1.80
    & 8.56 & 0.00 & 23.50 & 20.41 & 7.37
    & 0.00 & 13.33 & 5.41 & 10.65 & 15.94
    & \textbf{61.89} & 29.97 & \textbf{28.30} & \textbf{44.71} & \textbf{50.53} \\

     & \textbf{Ours}
    & \textbf{24.93} & \textbf{18.32} & \textbf{6.87}
    & \textbf{9.90} & \textbf{8.74} & \textbf{35.85} & \textbf{29.71} & \textbf{9.79}
    & \textbf{6.42} & \textbf{20.46} & 5.44 & \textbf{11.35} & \textbf{24.21}
    & 60.61 & \textbf{31.15} & 26.72 & 43.29 & 50.37 \\
    \midrule
     & Single frame
    & 19.59 & 17.28 & 10.20
    & \textbf{18.56} & 9.04 & 26.19 & 26.28 & \textbf{16.00}
    & 10.64 & 22.77 & 10.93 & 12.67 & 14.61
    & 17.66 & 10.29 & 9.75 & 41.03 & 47.38 \\

    DAOcc & Naive aggregation
    & 24.70 & 15.92 & 6.67
    & 14.28 & 1.06 & 28.02 & 25.30 & 14.04
    & 8.64 & 19.88 & 10.31 & 11.19 & 19.19
    & 58.71 & \textbf{29.25} & 22.26 & 49.81 & 58.54 \\

     & \textbf{Ours}
    & \textbf{28.78} & \textbf{22.97} & \textbf{13.85}
    & 15.02 & \textbf{10.77} & \textbf{36.60} & \textbf{34.63} & 14.48
    & \textbf{18.62} & \textbf{33.25} & \textbf{12.15} & \textbf{13.20} & \textbf{22.19}
    & \textbf{58.75} & 28.67 & \textbf{24.26} & \textbf{50.45} & \textbf{58.66} \\
    \bottomrule
  \end{tabular}
  }
\end{table*}

\begin{table*}[t]
  \centering
  \caption{
      \textbf{Per-class results of the ablations on DAOcc.}
      Per-class IoU of the settings in Tabs.~2 and~3 of the main paper.
      ``+ FMC'' uses uniform distillation, and flat prototype weighting is applied on top of FMC with 100 or 1000 prototypes.
      Best and second-best scores are \textbf{bold} and \underline{underlined}.
  }
  \label{tab:per_class_ablation}

  \setlength{\tabcolsep}{2.5pt}
  \renewcommand{\arraystretch}{1.06}

  \resizebox{\textwidth}{!}{%
  \begin{tabular}{
    l|
    >{\columncolor{gray!15}}c|
    >{\columncolor{gray!15}}c|
    >{\columncolor{gray!15}}c|
    *{15}{r}
  }
    \toprule

    \raisebox{11pt}{\strut Supervision}
    & \raisebox{11pt}{\strut $\mathrm{mIoU}$}
    & \raisebox{11pt}{\strut Dynamic}
    & \raisebox{11pt}{\strut Tail}
    & \occClass{barrier}{occBarrier}
    & \occClass{bicycle}{occBicycle}
    & \occClass{bus}{occBus}
    & \occClass{car}{occCar}
    & \occClass{cons. veh.}{occConstruction}
    & \occClass{motorcycle}{occMotorcycle}
    & \occClass{pedestrian}{occPedestrian}
    & \occClass{traffic cone}{occTrafficCone}
    & \occClass{trailer}{occTrailer}
    & \occClass{truck}{occTruck}
    & \occClass{drive. surf.}{occDrivable}
    & \occClass{sidewalk}{occSidewalk}
    & \occClass{terrain}{occTerrain}
    & \occClass{manmade}{occManmade}
    & \occClass{vegetation}{occVegetation} \\

    \midrule

    Naive aggregation
    & 24.70 & 15.92 & 6.67
    & 14.28 & 1.06 & 28.02 & 25.30 & 14.04
    & 8.64 & 19.88 & 10.31 & 11.19 & 19.19
    & 58.71 & \textbf{29.25} & 22.26 & 49.81 & \underline{58.54} \\

    + FMC
    & 27.14 & 20.31 & 6.69
    & 11.57 & 0.04 & 35.59 & 34.13 & \textbf{14.68}
    & 8.83 & 32.31 & 11.21 & \underline{13.42} & \underline{23.46}
    & 58.87 & \underline{29.18} & \textbf{25.84} & 49.93 & 58.07 \\

    + HRW
    & 26.08 & 18.31 & \underline{12.52}
    & 14.66 & \textbf{10.93} & 27.47 & 25.00 & 14.08
    & \underline{16.48} & 20.14 & 10.14 & 10.65 & 21.76
    & \underline{59.09} & 28.32 & \underline{24.69} & 50.01 & 57.76 \\

    + FMC + flat (100)
    & 26.99 & 20.57 & 8.82
    & 13.49 & 1.24 & \textbf{39.67} & 34.40 & 12.42
    & 12.93 & 28.24 & \textbf{12.28} & 13.05 & 22.58
    & 57.33 & 27.68 & 21.87 & 49.66 & 58.07 \\

    + FMC + flat (1000)
    & \underline{27.86} & \underline{21.76} & 9.25
    & \textbf{15.17} & 6.83 & \underline{37.12} & \underline{34.52} & 14.05
    & 10.45 & \textbf{33.98} & 10.48 & \textbf{13.46} & \textbf{23.70}
    & \textbf{59.12} & 28.69 & 22.48 & \underline{50.34} & 57.58 \\

    \textbf{+ FMC + HRW (Ours)}
    & \textbf{28.78} & \textbf{22.97} & \textbf{13.85}
    & \underline{15.02} & \underline{10.77} & 36.60 & \textbf{34.63} & \underline{14.48}
    & \textbf{18.62} & \underline{33.25} & \underline{12.15} & 13.20 & 22.19
    & 58.75 & 28.67 & 24.26 & \textbf{50.45} & \textbf{58.66} \\

    \bottomrule
  \end{tabular}
  }
\end{table*}

\begin{figure*}[t]
    \renewcommand{\thefigure}{C1}
    \centering
    \includegraphics[width=\linewidth]{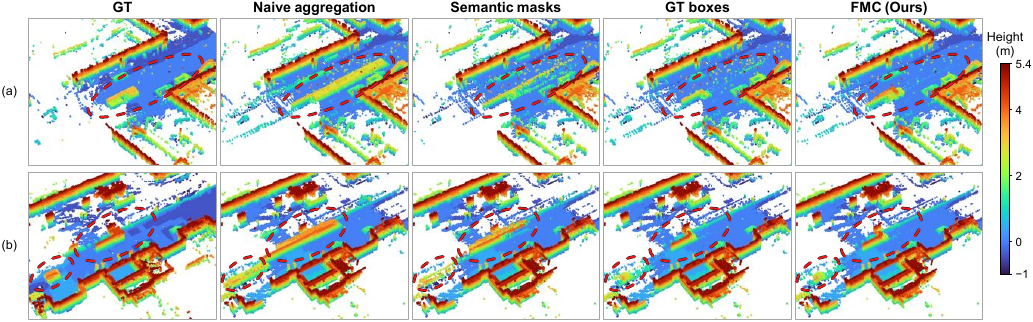}
    \caption{
        \textbf{Geometry targets of the motion handling strategies.}
        Targets of two scenes, (a) and (b), are colored by height, and red circles mark moving objects.
        GT denotes the Occ3D ground truth.
        Naive aggregation leaves ghosting trails of moving objects, which FMC removes without semantic classes or 3D annotations.
    }
    \label{fig:geometry_targets}
\end{figure*}

As shown in Tab.~\ref{tab:motion_handling}, FMC is within 0.16 points of the GT-box oracle in IoU on static regions, and the main differences appear on moving-object regions.
There, semantic masks reach an IoU of 44.70, only 3.89 points above naive aggregation (40.81 in Tab.~4 of the main paper), whereas FMC reaches 55.08.
FMC is within 3.21 points of the GT-box oracle and closes about 82\% of the gap between naive aggregation and the oracle, without semantic classes or 3D annotations.
The targets are visualized in Fig.~\ref{fig:geometry_targets}.

\subsection{Per-Class Results}
\label{app:per_class}

Tables~\ref{tab:per_class_networks} and~\ref{tab:per_class_ablation} report the per-class IoU behind Fig.~4 and Tabs.~2 and~3 of the main paper.

\begin{table}[t]
    \centering
    \caption{
        \textbf{Sensitivity of HRW to the reweighting strength.}
        Results with $K_\mathrm{c} = 100$ and $K_\mathrm{f} = 10$, where the first row is uniform distillation.
        Non-Tail is the mIoU over the 12 classes outside Tail.
        The default setting is shaded, and the best scores are \textbf{bold}.
    }
    \label{tab:hrw_strength}
    \footnotesize
    \setlength{\tabcolsep}{9pt}
    \begin{tabular}{@{}ccccc@{}}
        \toprule
        $\lambda_\mathrm{c}$ & $\lambda_\mathrm{f}$ & Tail\,$\uparrow$ & Non-Tail\,$\uparrow$ & mIoU\,$\uparrow$ \\
        \midrule
        0   & 0 & 6.69 & 32.25 & 27.14 \\
        \midrule
        0   & 2 & 13.41 & \textbf{32.61} & 28.77 \\
        \rowcolor{gray!15}
        0.5 & 2 & 13.85 & 32.51 & \textbf{28.78} \\
        1   & 2 & \textbf{14.29} & 31.93 & 28.40 \\
        \midrule
        0.5 & 0 & 7.52 & 32.36 & 27.39 \\
        0.5 & 1 & 10.26 & 31.84 & 27.53 \\
        \rowcolor{gray!15}
        0.5 & 2 & 13.85 & 32.51 & \textbf{28.78} \\
        0.5 & 3 & 14.21 & 31.91 & 28.37 \\
        \bottomrule
    \end{tabular}
\end{table}

\paragraph{Supervision settings.}
On every network, naive aggregation mainly improves the background classes over single frame, while bicycle and motorcycle drop or remain at zero (Tab.~\ref{tab:per_class_networks}).
Ours raises both classes above single frame and naive aggregation on all four networks, and changes the five background classes by at most 2.0 points relative to naive aggregation.

\paragraph{Ablations on DAOcc.}
In Tab.~\ref{tab:per_class_ablation}, FMC mainly improves moving classes such as bus, car, and pedestrian, but not bicycle and motorcycle.
HRW recovers these two classes, and flat prototype weighting recovers them only partly.

\subsection{Sensitivity of HRW to Hyperparameters}
\label{app:hrw_sensitivity}

We study the sensitivity of HRW to its hyperparameters with DAOcc, using the FMC targets and the training setup of the main paper.
Flat prototype weighting in Tab.~3 of the main paper uses a strength of $\lambda = 1$.

\paragraph{Reweighting strength.}
Table~\ref{tab:hrw_strength} varies $(\lambda_\mathrm{c}, \lambda_\mathrm{f})$ with $K_\mathrm{c} = 100$ and $K_\mathrm{f} = 10$.
The fine-level strength is the dominant factor.
At $\lambda_\mathrm{c} = 0.5$, raising $\lambda_\mathrm{f}$ from 0 to 1 and 2 improves Tail from 7.52 to 10.26 and 13.85, and mIoU from 27.39 to 27.53 and 28.78.
A further increase to $\lambda_\mathrm{f} = 3$ raises Tail only to 14.21 and lowers mIoU to 28.37.
The coarse-level strength has a smaller effect.
At $\lambda_\mathrm{f} = 2$, mIoU stays between 28.40 and 28.78 for $\lambda_\mathrm{c} \in \{0, 0.5, 1\}$, and a larger $\lambda_\mathrm{c}$ raises Tail at a small cost on the other classes.
Reweighting the coarse level alone ($\lambda_\mathrm{f} = 0$) raises Tail by only 0.83 points over uniform distillation, so the gain of HRW mainly comes from rebalancing fine patterns within each coarse group.
Across the settings in Tab.~\ref{tab:hrw_strength}, Tail ranges from 6.69 to 14.29, whereas the mIoU of the remaining 12 classes stays within 0.8 points, so the gains on tail classes do not come at the expense of the other classes.

\begin{table}[t]
    \centering
    \caption{
        \textbf{Sensitivity of HRW to the number of prototypes.}
        Results with $(\lambda_\mathrm{c}, \lambda_\mathrm{f}) = (0.5, 2)$.
        $K_\mathrm{f} = 1$ is the same setting as $\lambda_\mathrm{f} = 0$ in Tab.~\ref{tab:hrw_strength}, where only the coarse level is reweighted.
        Non-Tail is the mIoU over the 12 classes outside Tail.
        The default setting is shaded, and the best scores are \textbf{bold}.
    }
    \label{tab:hrw_prototypes}
    \footnotesize
    \setlength{\tabcolsep}{9pt}
    \begin{tabular}{@{}ccccc@{}}
        \toprule
        $K_\mathrm{c}$ & $K_\mathrm{f}$ & Tail\,$\uparrow$ & Non-Tail\,$\uparrow$ & mIoU\,$\uparrow$ \\
        \midrule
        50  & 10 & 9.81 & 31.13 & 26.87 \\
        \rowcolor{gray!15}
        100 & 10 & 13.85 & \textbf{32.51} & \textbf{28.78} \\
        200 & 10 & 7.67 & 31.77 & 26.95 \\
        \midrule
        100 & 1  & 7.52 & 32.36 & 27.39 \\
        \rowcolor{gray!15}
        100 & 10 & 13.85 & \textbf{32.51} & \textbf{28.78} \\
        100 & 20 & \textbf{14.17} & 31.78 & 28.26 \\
        \bottomrule
    \end{tabular}
\end{table}

\paragraph{Number of prototypes.}
Table~\ref{tab:hrw_prototypes} varies $(K_\mathrm{c}, K_\mathrm{f})$ with $(\lambda_\mathrm{c}, \lambda_\mathrm{f}) = (0.5, 2)$.
HRW is robust to the number of fine prototypes once the fine level exists: doubling $K_\mathrm{f}$ to 20 changes Tail by $+0.32$ and mIoU by $-0.52$ points, whereas a single level ($K_\mathrm{f} = 1$) loses most of the gain.
It is more sensitive to the number of coarse prototypes.
With $K_\mathrm{c} = 50$ or 200, Tail drops to 9.81 and 7.67 and mIoU to 26.87 and 26.95, which still improves Tail over uniform distillation (6.69) but no longer mIoU (27.14).
Note that the strengths are kept at the values selected for the default prototype counts and are not re-tuned for the other settings.

\section{Additional Qualitative Results}
\label{app:qualitative}
\setcounter{figure}{1}

\subsection{Geometry Targets}
\label{app:targets}

Figure~\ref{fig:geometry_targets} shows the geometry targets of the motion handling strategies compared in Tab.~\ref{tab:motion_handling}, together with naive aggregation and the ground truth.
Naive aggregation leaves ghosting trails along the paths of moving objects (red circles).
Semantic masks suppress the trails but leave residues, as in (b).
FMC removes the trails and keeps the moving objects compact, as with GT boxes.

\subsection{Occupancy Predictions}
\label{app:predictions}

\begin{figure*}[p]
    \centering
    \includegraphics[width=0.86\linewidth]{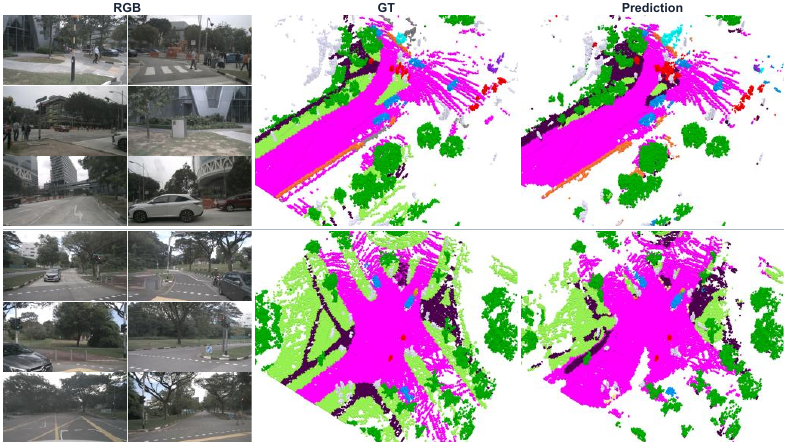}
    \caption{
        \textbf{Occupancy predictions over the full scene.}
        For two validation scenes, we show the six camera images, the ground truth, and the prediction of Ours-DAOcc, viewed from above.
        Both are shown within the camera visibility mask.
        Classes are colored as in Tabs.~\ref{tab:per_class_networks} and~\ref{tab:per_class_ablation}.
    }
    \label{fig:predictions}
\end{figure*}

Figure~5 of the main paper shows predictions in the front view only.
Figure~\ref{fig:predictions} shows the predictions of Ours-DAOcc over the full scene on two validation scenes, where each occupied voxel is assigned a class with the text queries in Tab.~\ref{tab:queries}.
The predictions follow the ground truth in the layout of the scene and in the objects on it, such as the cars, the pedestrians, and the motorcycle in the second scene.
Confusions remain between sidewalk and terrain, in line with the limitation discussed in the main paper.

\subsection{Open-Vocabulary Retrieval}
\label{app:retrieval}

\begin{figure*}[p]
    \centering
    \includegraphics[width=0.86\linewidth]{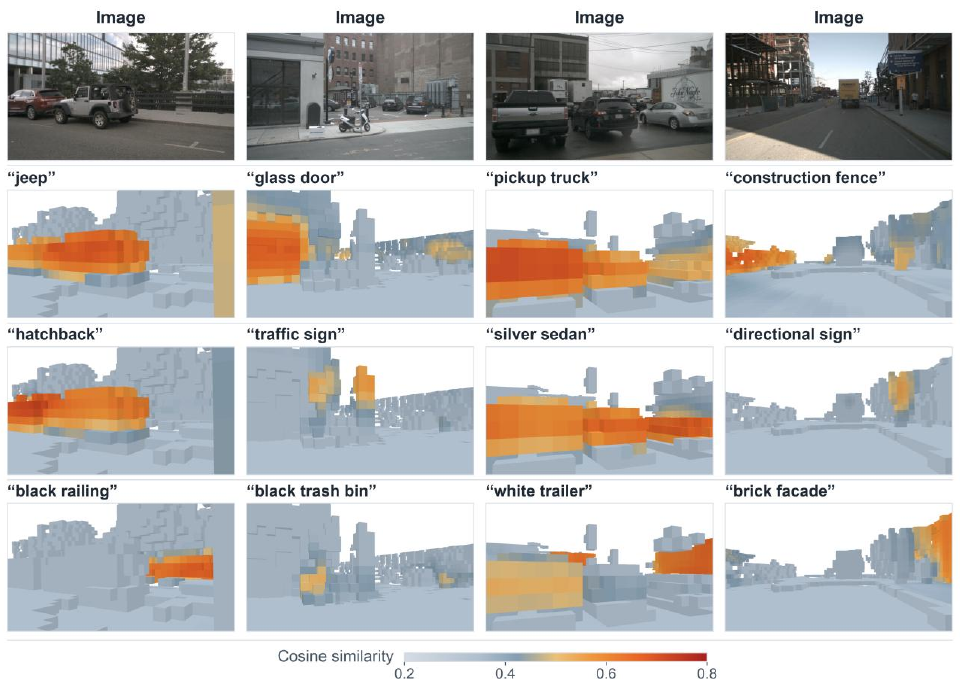}
    \caption{
        \textbf{Open-vocabulary retrieval.}
        Each column shows the image of a scene and, for three text queries, the cosine similarity between the query and the voxel embeddings predicted by Ours-DAOcc.
    }
    \label{fig:retrieval}
\end{figure*}

Figure~\ref{fig:retrieval} shows retrieval results of Ours-DAOcc on four validation scenes with three text queries each.
The queries are finer than those used for evaluation (Tab.~\ref{tab:queries}): they name object types (``jeep'', ``hatchback''), attributes (``silver sedan'', ``white trailer''), and parts of the background (``glass door'', ``brick facade'').
For each query, we compute the cosine similarity between its text embedding and the predicted voxel embeddings.
Within a scene, the highest similarity moves with the query, \eg, from the pickup truck to the sedan and the trailer in the third scene.

\clearpage

\end{document}